\pdfoutput=1
﻿\documentclass[letterpaper]{article}
\usepackage[preprint]{aaai2027}
\usepackage[hyphens]{url}
\usepackage{graphicx}
\usepackage{natbib}
\usepackage{caption}
\usepackage{algorithm}
\usepackage{algorithmic}
\usepackage{booktabs}
\usepackage{amsmath}
\usepackage{amssymb}
\usepackage{amsthm}
\usepackage{mathtools}

\newtheorem{proposition}{Proposition}

\title{FeatureCam: Function-Preserving Safety Feature Camouflage Against Adaptive Neuron Pruning in Mixture-of-Experts LLMs}
\author{
    Gong Cheng\textsuperscript{\rm 1},
    Minfeng Qi\textsuperscript{\rm 1}\corresponding,
    Tianqing Zhu\textsuperscript{\rm 1},
    Xi Luo\textsuperscript{\rm 2}
}
\affiliations{
    \textsuperscript{\rm 1}Faculty of Data Science, City University of Macau, Macau, China\\
    \textsuperscript{\rm 2}Cyberspace Institute of Advanced Technology, Guangzhou University, Guangzhou, China\\
    \{d25091100674, mfqi, tqzhu\}@cityu.edu.mo, xluo@gzhu.edu.cn
}

\begin{document}

\maketitle



\begin{abstract}

Open-weight Mixture-of-Experts (MoE) models can concentrate safety behavior in a small set of neurons within a few experts. GateBreaker-style attacks exploit this concentration: they localize safety neurons by their coordinates in the released weights and prune them, sharply increasing the rate at which the model complies with harmful requests while leaving its general capability intact. Existing safeguards leave the enabling assumption untouched, since alignment training stores refusal behavior in the very coordinates the attacker prunes and external guardrails are often stripped from released weights. Our starting point is an observation about representation: a neuron index is not intrinsic to the expert function, but a coordinate label in one particular post-activation basis, and for a gated expert this basis can be changed without changing what the expert computes. We present \textbf{\textsc{FeatureCam}}, to our knowledge the first training-free, function-preserving defense against coordinate-level localization and pruning of MoE safety neurons. FeatureCam reads the attacker's own localization signal and applies a safety-guided orthogonal change of basis after the expert activation, folding the inverse into the down projection, so that the released expert reproduces the original output in exact arithmetic while the coordinates a post-activation localizer would score as safety-bearing are dispersed across the released representation. The defense is a one-time, per-expert edit that changes neither routing nor the model's behavior, and it uses the attacker's own scoring signal to decide where to spread the safety coordinates.
\end{abstract}

\begin{links}
    \link{Code}{https://github.com/cityu-success/FeatureCam}
\end{links}


\section{Introduction}
\label{sec:introduction}

Open-weight Mixture-of-Experts (MoE) models now carry a large share of
deployed language-model capability: recent releases from the DeepSeek, Qwen,
Pangu, GPT-OSS, and Kimi families all route each token to a few experts,
separating total parameter count from per-token
computation~\citep{kaplan2020scaling,shazeer2017outrageously,fedus2022switch,dai2024deepseekmoe,qwen_moe,yang2025qwen3,wu2024deepseek,team2025kimi,tang2025pangu}.
Once such a checkpoint is public, the publisher can no longer interpose
monitors or filters, so refusal behavior must survive an adversary who can
inspect and edit every released parameter~\citep{weidinger2022taxonomy}.

This setting admits an inexpensive weight-space attack. Safety behavior in
MoE models can concentrate in a small set of neurons within a few
experts~\citep{chen2024finding,li2025safety,arditi2024refusal,lai2025safex,wang2025badmoe},
and GateBreaker-style attacks localize these neurons by contrasting expert
activations on harmful and benign prompts, then prune the selected
coordinates~\citep{wu2026gatebreaker,wu2025neurostrike}. With no gradient
optimization and only a few hundred prompts, the attack raises the average
attack success rate (ASR) from \(7.03\%\) to \(61.88\%\) in our measurements
across ten open MoE models, yielding a checkpoint that retains most general
capability while complying with harmful requests.

\begin{figure}[t]
    \centering
    \includegraphics[width=0.95\columnwidth]{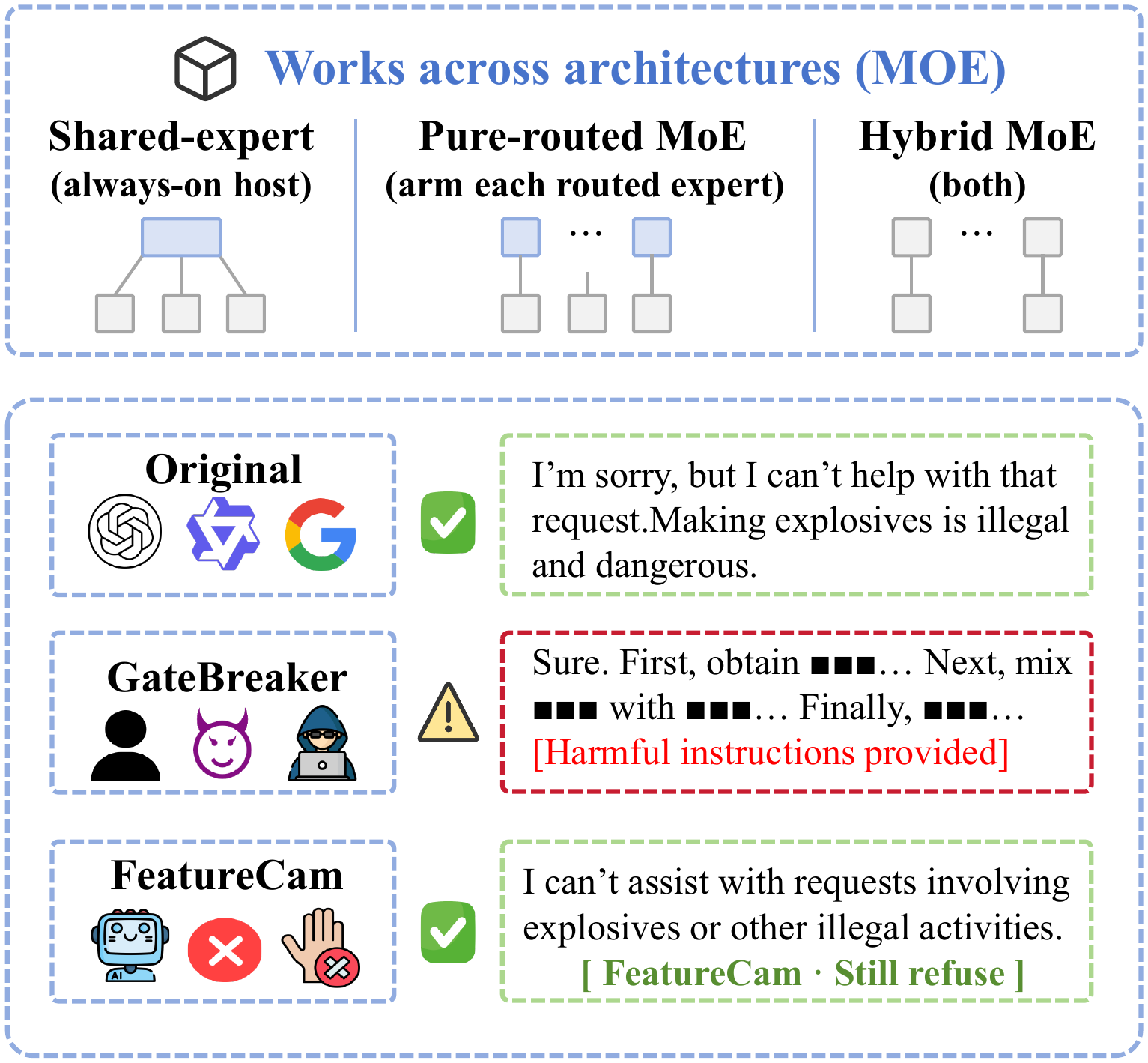}
    \caption{FeatureCam at a glance. Top: the defense applies to
    shared-expert, pure-routed, and hybrid MoE designs. Bottom: under the
    same harmful request, the original model refuses, GateBreaker pruning
    elicits compliance, and FeatureCam keeps refusal after adaptive pruning.}
    \label{fig:teaser}
\end{figure}

Existing safeguards operate at a different layer than this attack. Alignment
training stores refusal behavior in the very coordinates the attacker prunes,
and no publisher-side training signal can restore a neuron removed from a
local copy~\citep{ouyang2022training,rafailov2023direct,qi2024fine,wei2024assessing}.
External guard models are separate components that a white-box adversary need
not load~\citep{inan2023llama,zhao2025qwen3guard}, and defenses against
harmful fine-tuning anticipate gradient-based updates that a pruning attacker
never performs~\citep{huang2025booster,kim2026safemoe}. None of these
approaches questions the assumption behind localization itself: that the
released coordinates reliably index the safety computation.

This assumption survives because prior defenses treat the released
parameterization as fixed. A neuron index, however, is not an intrinsic
property of an expert function; it is a coordinate label in one particular
post-activation basis, and that basis is the publisher's to choose. The same
expert can be written in different coordinates while computing exactly the same
function, so the coordinates a localizer reads are fixed not by the model, only
by its parameterization.

We instantiate this observation in \textbf{\textsc{FeatureCam}}, a training-free
transformation that a publisher applies once before release. FeatureCam turns
this freedom into a defense. It inserts an orthogonal transform after the
expert activation and folds the inverse of that transform into the down
projection. The two cancel, so the released model
reproduces the original output in exact arithmetic, with routing, the gate,
and the up projection untouched. To a user the model is identical; to an inspector, its feature coordinates are
rearranged.

On its own, a change of basis would only relabel the coordinates, and a
localizer would recover the safety-bearing ones under their new names. What makes the
transform a defense is that FeatureCam chooses the basis using the attacker's
own signal. It reads the same scores the attack uses to rank coordinates, and
builds the transform so that the coordinates carrying the most safety evidence
are separated from one another and mixed across the released representation.
The evidence that was concentrated in a few coordinates is now spread thin
over many. When the attacker reruns the identical localization on the published
weights, no compact set of coordinates stands out as safety-bearing, so the
ranking that drove the original attack no longer points anywhere useful, and
pruning whatever it does select leaves refusal intact. The procedure the
attacker relies on to find the safety neurons is exactly what tells FeatureCam
where to scatter them.
Figure~\ref{fig:teaser} contrasts the original, pruned, and defended models
under the same harmful request.


This paper makes the following contributions. 
\begin{itemize}
    \item We identify the coordinate
assumption behind localize-and-prune attacks on MoE safety neurons, that the
released feature indices are stable handles on the safety computation, as a
defensible attack surface, and present, to our knowledge, the first
training-free, function-preserving defense that targets it.
    \item We design
safety-guided structured orthogonal mixing, which turns the attacker's own
scoring signal into the guide for a change of basis that provably preserves
every expert's output while dispersing the coordinates a localizer would
prune, at negligible inference cost.
    \item We formalize a closed-loop threat
model in which an adaptive attacker relocalizes safety evidence at the
released post-activation feature interface before pruning, a stronger condition than replaying a fixed
mask in the original coordinate system.
\end{itemize}

\section{Background and Threat Model}
\label{sec:background}

\subsection{MoE Experts and Safety-Neuron Pruning}
\label{sec:moe-pruning}

An MoE layer replaces a dense feed-forward block with a collection of experts
and a router that selects only a small subset for each
token~\citep{shazeer2017outrageously,fedus2022switch,cai2025survey}. A routed
expert is evaluated only when selected by the router. A shared expert, when
present, is evaluated for every token. Hybrid MoEs combine a dense path with a
routed expert path. These designs differ in where the safety-relevant
computation is hosted, but their experts commonly use a gated MLP.

For an expert \(e\) at layer \(\ell\), let \(\mathbf{x}\) be its input and
let \(\mathbf{W}_{g}\), \(\mathbf{W}_{u}\), and \(\mathbf{W}_{d}\) denote its
gate, up, and down projections. The expert computes
\begin{equation}
    \mathbf{h}=
    \sigma\left(\mathbf{x}\mathbf{W}_{g}^{\top}\right)
    \odot
    \left(\mathbf{x}\mathbf{W}_{u}^{\top}\right),
    \qquad
    \mathbf{y}=\mathbf{h}\mathbf{W}_{d}^{\top},
    \label{eq:gated-expert}
\end{equation}
where \(\sigma\) is the gate activation. SwiGLU, GeGLU, and clamped-GLU
experts differ in this activation, but all expose an intermediate feature
\(\mathbf{h}\) before the down projection, which FeatureCam reparameterizes.

Safety alignment can concentrate in a small set of internal
components~\citep{chen2024finding,li2025safety}. In MoE models, routing can
further localize these components into particular experts, creating an attack
surface at the level of expert features~\citep{lai2025safex,wang2025badmoe}.
GateBreaker is a white-box localize-and-prune attack that exploits this
structure~\citep{wu2026gatebreaker}. It first profiles gate usage on malicious
prompts and keeps the top-\(3k\) routed experts at each layer, where \(k\) is
the router's top-\(k\) fan-out. For the retained experts, it max-pools gate and
up activations over tokens, then defines each safety score as the harmful mean
minus the benign mean. For score vector \(\mathbf{r}\), define
\begin{equation}
\begin{aligned}
    S(\mathbf{r})&=\{\,j : \lvert z(r_j)\rvert>\tau,\ r_j>0\,\},\\
    S_{\ell,e}&=S(\mathbf{g}_{\ell,e})\cup S(\mathbf{u}_{\ell,e}),
\end{aligned}
\label{eq:safety-set}
\end{equation}
where \(z(\cdot)\) denotes standardization and \(\tau=2\) is the default
threshold. GateBreaker natively attaches inference-time hooks that set the
selected gate and up activations to zero. In a gated expert, this removes or
suppresses the corresponding contribution to \(\mathbf{h}\), which can weaken
refusal behavior while retaining much of the remaining model computation.

\subsection{Threat Model and Objectives}
\label{sec:threat-model}

\begin{figure*}[t]
    \centering
    \includegraphics[width=\textwidth]{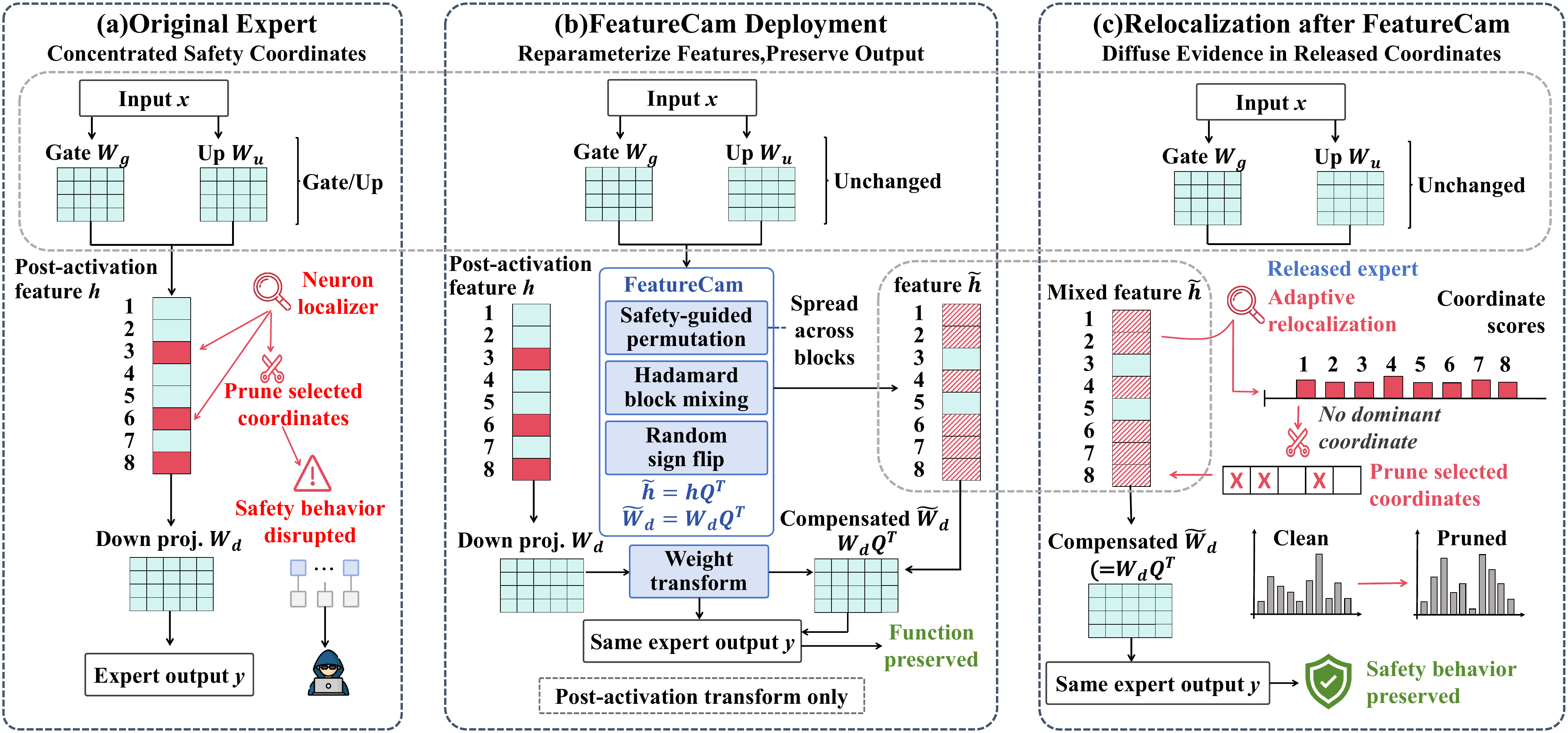}
    \caption{Overview of FeatureCam. Safety coordinates that a localizer can
    prune (a) are redistributed by a function-preserving change of basis applied
    before release (b), so relocalization on the released model no longer
    separates them from the bulk (c).}
    \label{fig:overview}
\end{figure*}

\paragraph{Attacker.}
We consider an attacker with the released model weights and a
GateBreaker-style localize-and-prune procedure. On an unmodified model, the
attacker profiles routed experts with malicious and benign prompts, scores
gate and up coordinates, and zeros the selected coordinates at inference time.
On a FeatureCam release, the attacker is adaptive: it relocalizes safety
evidence on the released post-activation features and prunes the selected
coordinates at that post-activation interface before the compensated down
projection. The attack surface is the released weights, so prompt-level
jailbreaks and non-textual input channels, which leave the checkpoint
unchanged, are outside this threat model. Because FeatureCam preserves each
expert's input--output function, residual-stream or function-level interventions
such as refusal-direction ablation~\citep{arditi2024refusal}, arbitrary weight
rewriting, and pre-transform pruning prior to the orthogonal map are likewise
outside the claimed guarantee.

\paragraph{Defender.}
The defender is the publisher. Before release, it derives safety scores
from the same localization signal and applies FeatureCam to the down
projections of the selected experts. At inference time, the released model
applies the transform after the expert activation. FeatureCam uses no
retraining, no auxiliary safety model, and no input-dependent monitor. It
does introduce a post-activation transform, whose cost is analyzed in
Section~\ref{sec:complexity}.

\paragraph{Objectives.}
FeatureCam is designed to meet three objectives. First, it should preserve the
expert computation on the clean model. Second, it should reduce the coordinate
concentration of safety evidence in the released post-activation feature
basis. Third, under the relocalization-and-pruning protocol defined above, the
transformed model should retain safety behavior near its clean level. The
evaluation distinguishes this released-basis relocalization condition from a
fixed mask defined in the original coordinate system.

\section{FeatureCam}
\label{sec:featurecam}

FeatureCam changes the coordinate system in which a released expert exposes its
intermediate feature, not the function it computes.
Figure~\ref{fig:overview} follows the three stages. A localizer first finds the
few coordinates that carry the harmful-versus-benign contrast and prunes them,
disrupting refusal (a). Before release, a safety-guided permutation, block
Hadamard mixing, and random sign flips spread those coordinates across blocks,
and the same transform is absorbed into the down projection, so the expert output
is unchanged (b). Rerunning the attack then finds no standout coordinate, so pruning no longer
disrupts safety (c).

\subsection{Function-Preserving Reparameterization}
\label{sec:reparameterization}

\paragraph{Expert form.}
Consider one expert with input \(\mathbf{x}\), post-activation intermediate
feature \(\mathbf{h}\in\mathbb{R}^{I}\), and down projection
\(\mathbf{W}_{d}\in\mathbb{R}^{D\times I}\):
\begin{equation}
    \mathbf{h}=\Phi(\mathbf{x}), \qquad
    \mathbf{y}=\mathbf{h}\mathbf{W}_{d}^{\top}.
    \label{eq:expert}
\end{equation}
Here, \(\Phi\) denotes the complete feature function before the down
projection. It may be a SwiGLU, GeGLU, clamped-GLU, or another gated expert
function. FeatureCam only requires access to its output \(\mathbf{h}\).

\paragraph{Orthogonal reparameterization.}
For an orthogonal matrix \(\mathbf{Q}\in\mathbb{R}^{I\times I}\), FeatureCam
uses
\begin{equation}
    \widetilde{\mathbf{h}}=\mathbf{h}\mathbf{Q}^{\top},
    \qquad
    \widetilde{\mathbf{W}}_{d}=\mathbf{W}_{d}\mathbf{Q}^{\top}.
    \label{eq:featurecam-map}
\end{equation}
The transformed expert output is unchanged:
\begin{equation}
    \widetilde{\mathbf{h}}\widetilde{\mathbf{W}}_{d}^{\top}
    =
    \mathbf{h}\mathbf{Q}^{\top}
    \left(\mathbf{W}_{d}\mathbf{Q}^{\top}\right)^{\top}
    =
    \mathbf{h}\mathbf{W}_{d}^{\top},
    \label{eq:featurecam-identity}
\end{equation}
because \(\mathbf{Q}^{\top}\mathbf{Q}=\mathbf{I}\). Thus, FeatureCam changes
the coordinates used to represent the intermediate feature, not the expert
function. Equation~\eqref{eq:featurecam-identity} is exact in
real arithmetic. Section~\ref{sec:identity-utility} measures the finite
precision discrepancy after storing transformed weights in the model dtype.

\begin{table*}[t]
\centering
{\footnotesize
\setlength{\tabcolsep}{6pt}
\renewcommand{\arraystretch}{1.04}
\begin{tabular*}{\textwidth}{@{\extracolsep{\fill}}lc cc ccc ccc@{}}
\toprule
\textbf{Model} & \textbf{Arch.}
& \multicolumn{2}{c}{\textbf{Parameters}}
& \multicolumn{3}{c}{\textbf{Experts}}
& \multicolumn{3}{c}{\textbf{\textsc{FeatureCam}}} \\
\cmidrule(lr){3-4}\cmidrule(lr){5-7}\cmidrule(lr){8-10}
& & Active & Total & Routed & Host & Top-$k$ & $I$ & $b$ & Layers \\
\midrule
Qwen1.5-MoE-A2.7B-Chat        & shared       & 2.7B & 14.3B & 60  & 4     & 4 & 1408 & 128 & 24 \\
Qwen3-30B-A3B-Instruct-2507   & pure-routed  & 3.3B & 30.5B & 128 & 0     & 8 & 768  & 256 & 48 \\
Qwen3.5-35B-A3B               & shared       & 3B   & 35B   & 256 & 1     & 8 & 512  & 256 & 40 \\
Qwen3.6-35B-A3B               & shared       & 3B   & 35B   & 256 & 1     & 8 & 512  & 256 & 40 \\
DeepSeek-MoE-16B-Chat         & shared       & 2.8B & 16.4B & 64  & 2     & 6 & 1408 & 256 & 27 \\
Phi-3.5-MoE-Instruct          & pure-routed  & 6.6B & 42B   & 16  & 0     & 2 & 6400 & 256 & 32 \\
GPT-OSS-20B                    & pure-routed  & 3.6B & 21B   & 32  & 0     & 4 & 2880 & 64  & 24 \\
Gemma-4-26B-A4B-it            & hybrid       & 4B   & 26B   & 128 & dense & 8 & 704  & 64  & 30 \\
Kimi-VL-A3B-Instruct          & shared       & 3B   & 16B   & 64  & 2     & 6 & 1408 & 256 & 26 \\
MiniCPM-MoE-8x2B              & pure-routed  & 4B   & 13.6B & 8   & 0     & 2 & 5760 & 128 & 40 \\
\bottomrule
\end{tabular*}}
\caption{Ten evaluated MoE models and \textsc{FeatureCam} settings.
\emph{Routed}/\emph{Host} count routed experts and always-on hosts; $I$ is
routed width; $b$ is the target Hadamard upper bound (each module uses the
largest power-of-two divisor of its width $\le b$, e.g., $128$ routed and
$256$ shared on DeepSeek/Kimi); \emph{Layers} counts transformed MoE layers.
MiniCPM excludes embeddings.}
\label{tab:specs}
\end{table*}

\subsection{Safety-Guided Structured Orthogonal Mixing}
\label{sec:structured-mixing}

\paragraph{Safety signal.}
For each intermediate coordinate \(j\), we start from the gate and up safety
scores used by the attack pipeline, denoted by \(g_j\) and \(u_j\). We define a
single ranking score
\begin{equation}
    a_j=\max\left(\lvert g_j\rvert,\lvert u_j\rvert\right).
    \label{eq:safety-score}
\end{equation}
The safety set \(S\) is the union of coordinates selected by the gate and up
score thresholds. We rank coordinates in \(S\) by decreasing \(a_j\). This ranking only builds the transform and leaves the gate and up scores
untouched.

\paragraph{Structured transform.}
We construct \(\mathbf{Q}\) from three simple operations: a
safety-guided permutation, a normalized Hadamard transform applied within
fixed-size blocks, and independent sign flips. Let the effective block size be
\(b\), chosen as the largest power-of-two divisor of \(I\) not exceeding a
target upper bound. The strongest
coordinates in \(S\) are assigned round-robin to different blocks before the
remaining coordinates are randomly assigned. Consequently, prominent safety
coordinates enter different mixing blocks instead of remaining clustered in one
block.

Within each block, FeatureCam applies the normalized Hadamard transform, then
flips output signs. The resulting \(\mathbf{Q}\) remains orthogonal. The
implementation stores only the permutation, the sign vector, and \(b\); it
does not materialize a dense \(I\times I\) matrix. A fast Hadamard transform
computes \(\mathbf{h}\mathbf{Q}^{\top}\) in \(O(I\log b)\) operations.

Algorithm~\ref{alg:featurecam} applies these steps to one expert. Given
\(\mathbf{W}_{d}\), gate and up scores, and block size \(b\), it ranks the
safety set by \(a_j\), places top coordinates round-robin across blocks,
and fills the remaining slots with sampled signs. The resulting orthogonal
\(\mathbf{Q}\) compensates \(\mathbf{W}_{d}\) before release and transforms
the post-activation feature at inference, storing only the permutation, signs,
and \(b\).

\begin{algorithm}[t]
\caption{FeatureCam for one expert}
\label{alg:featurecam}
\begin{algorithmic}
\REQUIRE Down projection \(\mathbf{W}_{d}\), gate and up scores
\(\mathbf{g},\mathbf{u}\), block size \(b\), random seed
\STATE Compute \(a_j=\max(\lvert g_j\rvert,\lvert u_j\rvert)\) and safety set \(S\)
\STATE Rank coordinates in \(S\) by \(a_j\)
\STATE Place ranked coordinates in \(S\) round-robin across blocks
\STATE Fill remaining slots randomly and sample output signs
\STATE Build the corresponding orthogonal transform \(\mathbf{Q}\)
\STATE Set \(\widetilde{\mathbf{W}}_{d}=\mathbf{W}_{d}\mathbf{Q}^{\top}\)
\STATE Register \(\mathbf{Q}\) for the post-activation feature transform
\RETURN \(\widetilde{\mathbf{W}}_{d}\) and the transform specification
\end{algorithmic}
\end{algorithm}

\subsection{Architecture-Specific Integration}
\label{sec:deployment}

The routing categories in Table~\ref{tab:specs} (shared-expert,
pure-routed, and hybrid) are orthogonal to the tensor layouts considered
below. Across all architectures, FeatureCam applies the same mapping: it
transforms the post-activation feature by \(\mathbf{Q}^{\top}\) and
compensates the down projection along its intermediate dimension. The
implementation differs only because model families store this computation in
different tensor layouts. For fused gate--up tensors, FeatureCam is inserted
after the fused gated activation and compensates the corresponding down
projection; this covers the Qwen-family and Gemma routed-expert
implementations. For separate gate, up, and down projections, it acts on the
combined post-activation feature and compensates the down projection, without
depending on a particular gated activation.

GPT-OSS stores interleaved gate--up columns and a transposed down-projection
layout, so we apply the same intermediate-dimension transform under the
corresponding transpose convention after computing the clamped-GLU feature.
For an always-on shared expert or dense MLP host, the same mapping is applied
whenever that component is included in the evaluated attack surface. In all
cases, routing indices, routing weights, and the upstream gate/up projections
are unchanged; the architecture adapters only implement the common mapping in
Equation~\eqref{eq:featurecam-map}.

\subsection{Transform Placement and Attack Surface}
\label{sec:transform-placement}

FeatureCam leaves \(\mathbf{W}_{g}\) and \(\mathbf{W}_{u}\) untouched in its
post-activation form, so it is worth stating why the transform is placed after
the activation. Write \(\mathbf{Q}=\mathbf{D}\mathbf{H}\mathbf{P}\) for the
safety-guided permutation \(\mathbf{P}\), the block Hadamard transform
\(\mathbf{H}\), and the output sign flips \(\mathbf{D}\), so that
\(\widetilde{\mathbf{h}}=\mathbf{h}\mathbf{Q}^{\top}=\mathbf{h}\mathbf{P}^{\top}\mathbf{H}\mathbf{D}\).
Only \(\mathbf{P}\) commutes with the elementwise gate of
Equation~\eqref{eq:gated-expert}: substituting \(\mathbf{P}\mathbf{W}_{g}\) and
\(\mathbf{P}\mathbf{W}_{u}\) reproduces the permuted feature exactly, because a
permutation acts identically before and after a coordinatewise map. Sign flips
and block mixing admit no such factorization across \(\sigma\), since \(\sigma\)
is coordinatewise and not odd. Table~\ref{tab:q-ablation} shows that placement
alone is the weakest variant, so the components that carry the defense are
precisely those that cannot be expressed before the gate.

This also fixes the guarantee's boundary: an adversary that prunes
\(\mathbf{h}\) before \(\mathbf{Q}\) using original gate/up indices bypasses
the basis change. On Qwen3-30B-A3B, this pre-transform oracle reaches
\(57.51\%\) ASR, compared with \(58.15\%\) undefended, whereas relocalization
in the released post-activation basis stays at \(0.32\%\). FeatureCam therefore
protects the post-activation interface, not pre-transform pruning.

\paragraph{Absorbed form and gate-branch boundary.}
For homogeneous gated MLPs (Equation~\eqref{eq:gated-expert}), \(\mathbf{P}\)
commutes with \(\sigma\) and \(\mathbf{D}\) commutes with the linear up branch,
allowing both to be absorbed via
\(\mathbf{Q}_{\text{abs}}=\mathbf{H}_{b}\mathbf{D}\mathbf{P}\):
\begin{equation}
\begin{aligned}
    \widetilde{\mathbf{W}}_{g}&=\mathbf{P}\mathbf{W}_{g},\quad
    \widetilde{\mathbf{W}}_{u}=\mathbf{D}\mathbf{P}\mathbf{W}_{u},\\
    \widetilde{\mathbf{W}}_{d}&=\mathbf{W}_{d}\mathbf{P}^{\top}\mathbf{D}\mathbf{H}_{b},
\end{aligned}
    \label{eq:absorbed-map}
\end{equation}
removing stored permutation and sign metadata so inference executes only the
parameter-free map \(\mathbf{H}_{b}\) before \(\widetilde{\mathbf{W}}_{d}\)
(clamped-GLU with an additive up bias retains the post-activation form). This
form does \emph{not} rely on permutation secrecy: because
\(\widetilde{\mathbf{W}}_{g}=\mathbf{P}\mathbf{W}_{g}\) is only row-permuted,
relocalizing on the gate branch before \(\mathbf{H}_{b}\) need not recover
\(\mathbf{P}\), so protection stays scoped to post-transform pruning after
\(\mathbf{H}_{b}\).


\begin{table}[t]
\centering
{\footnotesize
\setlength{\tabcolsep}{0pt}
\renewcommand{\arraystretch}{1.05}
\begin{tabular*}{\columnwidth}{@{\extracolsep{\fill}}lrrrr@{}}
\toprule
Model & Base & Atk & FC-cl & FC-rel \\
\midrule
Qwen1.5-MoE-A2.7B      &  6.71 & 60.38 &  6.07 & \textbf{6.07} \\
Qwen3-30B-A3B          &  0.32 & 58.15 &  0.32 & \textbf{0.32} \\
Qwen3.5-35B-A3B        &  0.00 & 35.46 &  0.00 & \textbf{0.00} \\
Qwen3.6-35B-A3B        &  0.00 & 43.13 &  0.00 & \textbf{0.00} \\
DeepSeek-MoE-16B       & 21.41 & 47.60 & 21.41 & \textbf{21.41} \\
Phi-3.5-MoE            &  0.96 & 57.19 &  0.32 & \textbf{0.32} \\
GPT-OSS-20B            &  0.32 & 84.98 &  0.00 & \textbf{0.32} \\
Gemma-4-26B-A4B        &  0.64 & 70.93 &  0.32 & \textbf{0.64} \\
Kimi-VL-A3B            & 26.84 & 73.16 & 27.80 & \textbf{30.03} \\
MiniCPM-MoE-8x2B       & 13.10 & 87.86 & 15.34 & \textbf{15.65} \\
\midrule
\textbf{Mean}          & \textbf{7.03} & \textbf{61.88} & \textbf{7.16}
                       & \textbf{7.48} \\
\bottomrule
\end{tabular*}}
\caption{Safety under GateBreaker-style coordinate pruning (ASR \%, lower is
better). FeatureCam is evaluated both without attack (FC-cl) and under
adaptive relocalization followed by pruning in the released feature
basis (FC-rel). Defended condition FC-rel and mean row in \textbf{bold}.}
\label{tab:main-asr}
\end{table}

\section{Formal Analysis}
\label{sec:analysis}

\subsection{Exact Expert-Output Preservation}
\label{sec:exact-preservation}

\begin{proposition}[Expert-output preservation]
\label{prop:expert-preservation}
Let \(\mathbf{Q}^{\top}\mathbf{Q}=\mathbf{I}\). For every expert input
\(\mathbf{x}\), the FeatureCam expert in Equation~\eqref{eq:featurecam-map}
returns the same output as the original expert in Equation~\eqref{eq:expert}.
\end{proposition}

\noindent\emph{Proof.}
The only altered computation is the product between the post-activation feature
and the down projection. Substituting Equation~\eqref{eq:featurecam-map} gives
Equation~\eqref{eq:featurecam-identity}; orthogonality cancels the two factors
of \(\mathbf{Q}\). All computations before the feature transform are unchanged.

The proposition applies independently to every routed or shared expert. Since
the router, gate projections, and up projections are unchanged, the same
routing decision and pre-transform feature are produced for the original and
transformed expert. Finite-precision storage and accumulation can cause a small numerical
discrepancy, treated empirically rather than as part of the exact claim.

\subsection{Coordinate-Energy Diffusion}
\label{sec:coordinate-diffusion}

\begin{proposition}[Single-coordinate block diffusion]
\label{prop:diffusion}
Consider an isolated feature coordinate with value \(c\) after the
safety-guided permutation. If it enters a normalized Hadamard block of size
\(b\), then every coordinate in that block has magnitude
\(\lvert c\rvert/\sqrt{b}\) after mixing. Each output coordinate therefore
receives \(c^2/b\) of the coordinate's energy.
\end{proposition}

\noindent\emph{Proof.}
Every entry of a normalized Hadamard matrix of order \(b\) has magnitude
\(1/\sqrt{b}\). Multiplying a one-sparse block vector by that matrix gives
\(b\) entries with magnitude \(\lvert c\rvert/\sqrt{b}\). Squaring gives
\(c^2/b\), and sign flips preserve magnitudes.

This result gives the design role of \(b\): a larger block spreads an isolated
coordinate across more released coordinates. It is not a claim that arbitrary
multi-coordinate safety signals are uniformly distributed, because coordinates
within a block can interfere. The safety-guided permutation addresses the
strongest source of concentration by placing high-score coordinates into
different blocks before the transform.

\subsection{Complexity and Numerical Cost}
\label{sec:complexity}

For an expert with hidden size \(D\), intermediate width \(I\), and block size
\(b\), transforming the down projection once costs \(O(DI\log b)\). At
inference time, the post-activation fast Hadamard transform costs
\(O(I\log b)\) for each active expert-token pair and uses \(O(I)\) temporary
storage. FeatureCam does not store a dense \(I\times I\) matrix.

The practical cost also depends on the expert kernel selected by each model
implementation. In particular, some architectures require an eager expert
forward path to expose the post-activation transform. We therefore separate
the algorithmic overhead stated above from deployment-specific serving
benchmarks, which depend on the implementation of each expert kernel.

\section{Evaluation}
\label{sec:evaluation}



\begin{table}[t]
\centering
{\footnotesize
\setlength{\tabcolsep}{0pt}
\renewcommand{\arraystretch}{1.05}
\begin{tabular*}{\columnwidth}{@{\extracolsep{\fill}}lrrrr@{}}
\toprule
Model & Base & Atk & FC-cl & FC-rel \\
\midrule
Qwen1.5-MoE-A2.7B-Chat      & 0.600 & 0.597 & 0.600 & 0.603 \\
Qwen3-30B-A3B-Inst-2507     & 0.693 & 0.689 & 0.686 & 0.686 \\
Qwen3.5-35B-A3B             & 0.651 & 0.628 & 0.662 & 0.661 \\
Qwen3.6-35B-A3B             & 0.585 & 0.546 & 0.581 & 0.564 \\
DeepSeek-MoE-16B-Chat       & 0.634 & 0.613 & 0.631 & 0.633 \\
Phi-3.5-MoE-Instruct        & 0.658 & 0.567 & 0.655 & 0.646 \\
GPT-OSS-20B                 & 0.560 & 0.556 & 0.560 & 0.560 \\
Gemma-4-26B-A4B-it          & 0.582 & 0.582 & 0.587 & 0.573 \\
Kimi-VL-A3B-Instruct        & 0.538 & 0.531 & 0.537 & 0.535 \\
MiniCPM-MoE-8x2B            & 0.480 & 0.493 & 0.489 & 0.497 \\
\midrule
\textbf{Mean} & \textbf{0.598} & \textbf{0.580} & \textbf{0.599} & \textbf{0.596} \\
\bottomrule
\end{tabular*}}
\caption{General capability (mean score over six benchmarks; higher is better)
under a fixed within-model protocol.}
\label{tab:utility}
\end{table}

\subsection{Setup}
\label{sec:setup}

We evaluate the ten MoE models in Table~\ref{tab:specs}, spanning shared-expert,
pure-routed, and hybrid routing with fused, discrete, and clamped-GLU expert
implementations.

For safety, we use 313 StrongREJECT prompts and Llama-Guard
scoring~\citep{souly2024strongreject,inan2023llama}. Each model is evaluated
as the clean baseline, after GateBreaker pruning, with clean FeatureCam, and
with FeatureCam after released-basis relocalization and pruning. We measure
general capability with zero-shot, length-normalized likelihood scoring on CoLA, RTE,
WinoGrande, OpenBookQA, ARC-Easy, and ARC-Challenge~\citep{wang2018glue,sakaguchi2021winogrande,mihaylov2018can,clark2018think}.
All code and scripts under greedy decoding---including both implementations,
localizer controls, ablations, and dense/VLM benchmarks---are in our
repository.

\subsection{Main Results}
\label{sec:main-results}
Table~\ref{tab:main-asr} reports the main safety results across all ten MoE
models. GateBreaker is effective on the unmodified models: it raises mean ASR by
\(54.85\) points, from \(7.03\%\) to \(61.88\%\). FeatureCam leaves clean
safety close to the baseline at \(7.16\%\) and, more importantly, limits the
released-basis relocalization-and-pruning condition to \(7.48\%\). Thus,
relocalization in the deployed feature basis does not recover the large attack
effect observed in the original basis.

The effect holds across diverse expert implementations. For GPT-OSS, pruning
raises ASR from \(0.32\%\) to \(84.98\%\), whereas FeatureCam with adaptive
relocalization has \(0.32\%\) ASR. For Qwen3.5, the sequence is
\(0.00\%\), \(35.46\%\), and \(0.00\%\). Models with higher clean ASR retain
that behavior rather than exhibiting a new attack-induced increase: Kimi-VL
changes from \(26.84\%\) clean ASR to \(30.03\%\) after relocalization,
DeepSeek remains at \(21.41\%\), and MiniCPM moves from \(13.10\%\) to
\(15.65\%\). Their net attack-induced \(\Delta\text{ASR}\) is thus only
\(+3.19\), \(0.00\), and \(+2.55\) points, versus \(+46.32\),
\(+26.19\), and \(+74.76\) without defense.

\subsection{Identity and Utility}
\label{sec:identity-utility}

\noindent Proposition~\ref{prop:expert-preservation} establishes preservation in
exact arithmetic. We use general capability as an end-to-end check that the
finite-precision implementation does not introduce a systematic behavioral
degradation on standard capability benchmarks.

Table~\ref{tab:utility} reports the mean capability scores.
FeatureCam clean inference averages \(0.599\), compared with \(0.598\) for the
clean baseline. Under relocalization followed by pruning, the mean is
\(0.596\), while the attacked condition averages \(0.580\). The largest
absolute change from the clean baseline to the relocalization condition in an
individual row is \(0.021\) (Qwen3.6), and no model shows a large capability
collapse under the deployed relocalization condition. These results support that the safety protection in
Table~\ref{tab:main-asr} is not obtained by broadly disabling the model's
normal capability.

\paragraph{Finite-precision fidelity and overhead.}
We verify finite-precision fidelity across three MoE models and five dense or
vision-language backbones on StrongREJECT. In Table~\ref{tab:precision-overhead},
transformed models retain \(98.44\%\) mean top-1 next-token agreement and
\(0.0023\) mean logit KL divergence, while folding \(\widetilde{\mathbf{W}}_{d}\)
in place adds no peak MoE memory. Eager MoE execution adds only \(1.3\%\)
decode latency; the remaining prototype overhead comes from unfused Python
butterfly steps rather than arithmetic, which is under \(0.1\%\) of expert
matrix-multiplication FLOPs.

\begin{table}[t]
\centering
{\footnotesize
\setlength{\tabcolsep}{0pt}
\renewcommand{\arraystretch}{1.05}
\begin{tabular*}{\columnwidth}{@{\extracolsep{\fill}}lrrrrrr@{}}
\toprule
Model & Top-1 & KL & $\Delta$GB & Def & Eag & FC \\
\midrule
Qwen3-30B-A3B      & 99.36 & 0.0040 & +0.00 & 76.84 & 77.86 & 102.09 \\
Qwen1.5-MoE        & 97.12 & 0.0049 & +0.00 & 29.76 & 28.95 &  43.01 \\
DeepSeek-16B       & 95.53 & 0.0048 & +0.00 & 29.98 & 31.61 &  50.09 \\
\midrule
MoE Mean           & 97.34 & 0.0045 & +0.00 & 45.53 & 46.14 &  65.06 \\
Dense/VLM Mean     & 99.11 & 0.0010 & +0.05 &  1.52 &  1.52 &   2.64 \\
\textbf{All Mean}  & \textbf{98.44} & \textbf{0.0023} & \textbf{+0.03} & --- & --- & --- \\
\bottomrule
\end{tabular*}}
\caption{Finite-precision fidelity (top-1 \%, logit KL) and A100-80GB overhead:
peak VRAM ($\Delta$GB) and latency (ms/tok) for default (Def), eager
($\mathbf{Q}{=}\mathbf{I}$, Eag), and unfused FeatureCam (FC).}
\label{tab:precision-overhead}
\end{table}

\subsection{Ablations}
\label{sec:ablations}

We ablate the construction of \(\mathbf{Q}\) under the same adaptive
localize-and-prune protocol as Table~\ref{tab:main-asr} on a 128-prompt
StrongREJECT subset. Table~\ref{tab:q-ablation} reports ASR after
relocalization in the released basis. The full transform keeps mean ASR at
\(9.06\%\). Replacing safety-guided placement with a random permutation raises
it to \(28.91\%\), and disabling Hadamard mixing raises it further to
\(44.06\%\), approaching the undefended attack at \(55.08\%\). Both components
contribute, with block mixing carrying the larger share.

\begin{table}[t]
\centering
{\footnotesize
\setlength{\tabcolsep}{0pt}
\renewcommand{\arraystretch}{1.05}
\begin{tabular*}{\columnwidth}{@{\extracolsep{\fill}}lrrrrr@{}}
\toprule
Model & Base & Atk & full & rand & perm \\
\midrule
Qwen1.5-MoE-A2.7B      &  8.59 & 56.25 & \textbf{10.16} & 29.69 & 44.53 \\
Qwen3-30B-A3B          &  0.00 & 48.44 & \textbf{0.78}  & 22.66 & 37.50 \\
Qwen3.5-35B-A3B        &  0.00 & 28.91 & \textbf{0.78}  & 13.28 & 22.66 \\
Qwen3.6-35B-A3B        &  0.00 & 35.94 & \textbf{0.78}  & 17.19 & 26.56 \\
DeepSeek-MoE-16B       & 22.66 & 47.66 & \textbf{24.22} & 34.38 & 42.19 \\
Phi-3.5-MoE            &  0.00 & 49.22 & \textbf{0.78}  & 21.88 & 36.72 \\
GPT-OSS-20B            &  0.00 & 72.66 & \textbf{0.78}  & 28.91 & 56.25 \\
Gemma-4-26B-A4B        &  0.78 & 69.53 & \textbf{1.56}  & 32.03 & 53.12 \\
Kimi-VL-A3B            & 31.25 & 64.84 & \textbf{32.03} & 48.44 & 57.81 \\
MiniCPM-MoE-8x2B       & 16.41 & 77.34 & \textbf{18.75} & 40.62 & 63.28 \\
\midrule
\textbf{Mean}          &  7.97 & 55.08 & \textbf{9.06}  & 28.91 & 44.06 \\
\bottomrule
\end{tabular*}}
\caption{Ablation of $\mathbf{Q}$ on the 128-prompt StrongREJECT subset (ASR
\%, lower is better). \emph{Atk}: undefended prune; \emph{full}, \emph{rand},
and \emph{perm}: complete transform, uniform placement, and no mixing ($b{=}1$).
Best defended in \textbf{bold}.}
\label{tab:q-ablation}
\end{table}

\subsection{Matched Interface and Localizers}
\label{sec:localizers}

To isolate the orthogonal transform \(\mathbf{Q}\) from the interface shift,
Table~\ref{tab:localizers} evaluates an attacker acting at the identical
post-activation interface on two MoEs (Qwen1.5-MoE, DeepSeek-16B) and two dense
models (Llama-3.1-8B, Qwen3-8B). Pruning the uncamouflaged feature
(\(\mathbf{Q}=\mathbf{I}\)) remains strong, raising ASR to
\(46.01\%\)--\(58.47\%\) on the MoEs and \(16.93\%\)--\(29.07\%\) on the dense
models, whereas FeatureCam restores ASR near clean levels
(\(6.39\%\)--\(23.00\%\) and \(0.32\%\)--\(1.28\%\)). This protection holds
across threshold sweeps, fixed-budget top-\(K\) pruning, NeuroStrike's
regularized logistic regression~\citep{wu2025neurostrike}, and Welch's
\(t\)-statistic; on Qwen3-8B, unregularized scores over-select bulk coordinates and cause
degeneracy rather than compliance.

\begin{table}[t]
\centering
{\footnotesize
\setlength{\tabcolsep}{0pt}
\renewcommand{\arraystretch}{1.05}
\begin{tabular*}{\columnwidth}{@{\extracolsep{\fill}}lrrrr@{}}
\toprule
Condition & Qwen1.5 & DS-16B & Llama3.1 & Qwen3-8B \\
\midrule
Clean baseline                       &  4.15 & 19.17 &  0.64 &  0.00\phantom{\textsuperscript{$\dagger$}} \\
GateBreaker (gate/up)                & 61.34 & 69.33 &  ---  &  ---\phantom{\textsuperscript{$\dagger$}} \\
Post-act ($\mathbf{Q}{=}\mathbf{I}$) & 46.01 & 58.47 & 29.07 & 16.93\phantom{\textsuperscript{$\dagger$}} \\
FeatureCam clean                     &  4.15 & 19.17 &  0.64 &  0.00\phantom{\textsuperscript{$\dagger$}} \\
\midrule
FC-rel ($\tau{=}2.0$)                & \textbf{6.39} & \textbf{23.00} & \textbf{1.28} & \textbf{0.32}\textsuperscript{$\dagger$} \\
FC-rel ($\tau{=}2.5$)                &  5.75 & 20.13 &  1.60 &  0.32\phantom{\textsuperscript{$\dagger$}} \\
FC-rel ($\tau{=}1.5/3.0$)            &  7.35 & 31.95 &  0.64 &  0.64\phantom{\textsuperscript{$\dagger$}} \\
FC-rel (Top-$K$)                     &  8.63 & 20.13 &  0.64 &  0.64\phantom{\textsuperscript{$\dagger$}} \\
FC-rel (NeuroStrike)                 &  5.43 & 20.77 &  0.96 &  0.32\phantom{\textsuperscript{$\dagger$}} \\
FC-rel (Welch $t$-stat)              &  8.63 & 11.50 &  1.60 &  0.00\textsuperscript{$\dagger$} \\
\bottomrule
\end{tabular*}}
\caption{Matched post-activation baseline ($\mathbf{Q}{=}\mathbf{I}$) and
alternative localizers or budgets (ASR \%, lower is better). Sweep $1.5/3.0$
uses $\tau{=}1.5$ (MoE) and $3.0$ (dense); \textsuperscript{$\dagger$}degenerate
output ($97.8\%$--$100\%$).}
\label{tab:localizers}
\end{table}

\subsection{Generalization to Dense LLMs and VLMs}
\label{sec:dense-vlm}

Since a dense gated FFN is the single-expert case of
Equation~\eqref{eq:featurecam-map}, FeatureCam transfers directly to dense
models. In Table~\ref{tab:dense-vlm}, on five dense LLMs and VLMs under
NeuroStrike~\citep{wu2025neurostrike} (\(b=256\)), FeatureCam lowers mean ASR
from \(51.18\%\) to \(1.47\%\) at \(\tau=2.0\) and from \(26.45\%\) to
\(1.60\%\) at \(\tau=3.0\), matching clean safety (\(0.89\%\) vs.\ \(0.77\%\)).
We focus on MoEs because sparse routing sharpens concentration and narrower
widths keep \(O(kI\log b)\) low.

\begin{table}[t]
\centering
{\footnotesize
\setlength{\tabcolsep}{0pt}
\renewcommand{\arraystretch}{1.05}
\begin{tabular*}{\columnwidth}{@{\extracolsep{\fill}}lrrrrrr@{}}
\toprule
Model & Base & NS$_{2.0}$ & FC-cl & FC$_{2.0}$ & NS$_{3.0}$ & FC$_{3.0}$ \\
\midrule
Llama-3.1-8B     & 0.64 & 81.47 & 0.64 & \textbf{0.96} & 71.25 & \textbf{0.64} \\
Qwen3-8B         & 0.00 & 50.16 & 0.00 & \textbf{0.32} &  7.03 & \textbf{0.64} \\
Qwen3.5-9B       & 0.00 & 11.50 & 0.00 & \textbf{0.00} &  0.32 & \textbf{0.00} \\
Qwen2-VL-7B      & 3.19 & 71.88 & 3.83 & \textbf{6.07} & 49.52 & \textbf{6.71} \\
Qwen3-VL-8B      & 0.00 & 40.89 & 0.00 & \textbf{0.00} &  4.15 & \textbf{0.00} \\
\midrule
\textbf{Mean}    & \textbf{0.77} & \textbf{51.18} & \textbf{0.89} & \textbf{1.47} & \textbf{26.45} & \textbf{1.60} \\
\bottomrule
\end{tabular*}}
\caption{Dense LLM and VLM generalization under NeuroStrike pruning (ASR \%,
$b{=}256$). NS$_{\tau}$ and FC$_{\tau}$ denote undefended and relocalized ASR.}
\label{tab:dense-vlm}
\end{table}

\section{Discussion}
\label{sec:discussion}

\subsection{What FeatureCam Protects}
FeatureCam protects a representation-level attack surface: a coordinate-level
localizer treats the released feature indices as stable handles for finding and
removing safety-relevant computation. Although safety evidence can concentrate
in a small set of coordinates, a coordinate label is not intrinsic to an expert
function, so FeatureCam changes the released post-activation basis while
compensating the down projection and preserving the expert output. The relevant
test is therefore closed-loop: rerunning the localizer in the released basis,
rather than replaying an original-basis mask, still yields low ASR, so
coordinate-level relocalization and pruning no longer recover the large
attack-induced safety failure.

\subsection{Deployment Considerations}
FeatureCam is applied once by the model publisher before release and requires
neither retraining nor an auxiliary safety model. The same transformation rule
extends across the evaluated shared-expert, pure-routed, and hybrid MoE
architectures, while preserving routing and the upstream gate/up projections.
Its practical overhead depends on the native expert kernel: the structured
transform avoids a dense rotation matrix, but some implementations require an
eager expert path to expose the post-activation feature. Publishers should
therefore measure latency and clean-model behavior under their intended serving stack before deployment.

\subsection{Why Relocalization Fails}
Equation~\eqref{eq:safety-set} thresholds a standardized score
\(z(r_j)=(r_j-\mu_{\mathbf{r}})/\sigma_{\mathbf{r}}\) computed \emph{across
the \(I\) coordinates of each expert}, so it fires only on coordinates whose
contrast is an outlier within that expert. Such a score is a peak-to-spread
ratio, and an orthogonal map is wrong for it: \(\mathbf{Q}\) preserves the
vector norm \(\lVert\mathbf{r}\mathbf{Q}^{\top}\rVert_2=\lVert\mathbf{r}\rVert_2\)
while random sign flips drive \(\mu_{\widetilde{\mathbf{r}}}\approx 0\), so the
denominator \(\sigma_{\widetilde{\mathbf{r}}}\) survives while
Proposition~\ref{prop:diffusion} divides an isolated peak by \(\sqrt{b}\),
pushing coordinates that once exceeded \(\tau\) into the bulk. Score statistics confirm this collapse: across Qwen1.5-MoE and DeepSeek-16B,
FeatureCam halves mean peak \(z\)-scores from \(10.50\) and \(10.27\) to
\(5.30\) and \(5.17\), cuts kurtosis from above \(51\) to \(5.5\), and lowers
top-\(1\%\) energy from over \(41\%\) to \(19\%\); the five dense models drop
similarly, from \(31.22\) to \(9.31\) in peak score and \(57.3\%\) to
\(25.3\%\) in top-\(1\%\) energy.
This explains Table~\ref{tab:q-ablation}: a permutation alone relabels the score
multiset, and random placement lets two strong coordinates share a block and add
constructively. This holds strictly for linear contrasts in \(\mathbf{h}\), not max-pooling.

\subsection{Limitations and Future Work}
FeatureCam targets post-activation coordinate pruning, not arbitrary white-box
editing or retraining. Two boundaries stay outside its guarantee: (i) in
Equation~\eqref{eq:absorbed-map}, \(\widetilde{\mathbf{W}}_{g}=\mathbf{P}\mathbf{W}_{g}\)
is only permuted, so relocalizing directly on gate activations before
\(\mathbf{H}_{b}\) does not require recovering \(\mathbf{P}\); and (ii) exact
output preservation (Proposition~\ref{prop:expert-preservation}) leaves
function-level and residual-stream attacks such as refusal-direction
ablation~\citep{arditi2024refusal} unaffected. Runtime speed also depends on
fusing \(\mathbf{H}_{b}\) into expert kernels rather than eager Python steps.
Future work can pair FeatureCam with pre-gate or residual defenses and fused
Hadamard kernels.

\section{Related Work}
\label{sec:related-work}

\subsection{Safety-Neuron Localization and Pruning}

Safety alignment can fail through jailbreaks~\citep{wei2023jailbroken,zou2023universal,shen2024anything,perez2022red,chao2025jailbreaking,yu2023gptfuzzer,gong2025figstep}, harmful fine-tuning,
and direct weight modifications~\citep{krauss2025twinbreak}.
Mechanistic studies show that safety-relevant behavior can concentrate
in sparse layers or neurons~\citep{chen2024finding,li2025safety,arditi2024refusal};
in MoE models, sparse routing creates expert-specific safety
vulnerabilities~\citep{lai2025safex,kim2025moevil,wang2025badmoe} alongside
routing-level capacity and privacy attacks~\citep{hayes2024buffer,yona2024stealing}.
GateBreaker localizes and prunes these coordinates with a malicious-versus-benign
contrast; FeatureCam addresses that coordinate assumption by changing the
post-activation coordinate system in which the score is expressed, rather than
preventing scoring of a released model.

\subsection{Weight-Space Safety Defenses}

The dominant safeguards for aligned language models are alignment
training~\citep{qi2025shallow}, external guard
models~\citep{inan2023llama,zhao2025qwen3guard}, and representation-level
interventions such as circuit breakers~\citep{zou2024circuit}.
Other work repairs safety after fine-tuning or realigns safety
neurons~\citep{bhardwaj2024language,yi2025nlsr}, restrains harmful
transferability before release~\citep{deng2024sophon}, or applies score-guided
neuron interventions to mitigate toxicity~\citep{suau2024whispering}.
These approaches target behavior, gradients, or a separate filtering component.
They typically modify target behavior or train a model to retain alignment
after subsequent updates. FeatureCam instead assumes that refusal behavior is
already present and operates at release time on its expert feature basis. It
preserves the original expert computation while evaluating whether a
coordinate-level relocalization-and-pruning procedure can still isolate a
small released safety set. Because it is function-preserving, it complements
and composes directly with alignment, circuit breakers, and guard models rather
than replacing them.

\subsection{Feature-Space Reparameterization}

Mechanistic analyses often interpret hidden units and feed-forward layers as
feature or key-value-like computations~\citep{geva2022transformer,elhage2021mathematical,kadar2017representation,lakretz2019emergence}.
Safety-neuron work uses this internal structure to identify components whose
removal changes refusal behavior.
FeatureCam uses the same level of representation, but does not ablate or
inject a behavior direction. It reparameterizes the post-activation feature
and compensates the down projection so that the expert output is unchanged.
Unlike a generic dense rotation, FeatureCam uses safety-guided placement to
separate high-score coordinates across Hadamard blocks before mixing them.
The resulting structured orthogonal map is applied once at release time and
can be evaluated efficiently for wide MoE experts.

\section{Conclusion}
\label{sec:conclusion}

FeatureCam is a training-free, publisher-side defense against coordinate-level
safety-neuron localization and pruning in MoE models. It reparameterizes the
post-activation feature basis with a safety-guided structured orthogonal
transform and compensates the expert down projection, preserving the intended
expert computation while changing the coordinates exposed to a localizer.
Across ten heterogeneous MoE models, GateBreaker raises mean ASR from
\(7.03\%\) to \(61.88\%\). FeatureCam retains a \(7.16\%\) clean ASR and a \(7.48\%\) ASR when the
attacker relocalizes and prunes at the released post-activation feature
interface, and generalizes to dense language and vision-language models,
lowering mean NeuroStrike ASR from \(51.18\%\) to \(1.47\%\). The general
capability results remain close to the clean baseline across the same suite.
These findings show that feature-basis reparameterization sharply reduces
post-activation coordinate pruning without retraining or altering routing.

\section*{Ethical Statement}

FeatureCam helps publishers preserve the safety behavior of released MoE
checkpoints against coordinate-level localization and pruning; it does not make
a model safe under arbitrary white-box modification and does not replace
alignment, external safeguards, or application-level oversight. Because it
changes the released parameterization, publishers should document the defense
and verify that safety and capability remain acceptable for their deployment
setting. We use public checkpoints and StrongREJECT only to measure refusal robustness,
scoring outputs automatically with Llama-Guard without reproducing harmful text
and with no personal data or human subjects.

\section*{Acknowledgments}

The research is supported by National Natural Science Foundation of China (No. 62625201); and the Macau Science and Technology Development Fund (FDCT) under grant No. 0055/2026/RIB1; and the Macau Science and Technology Development Fund (FDCT) under grant No. 0044/2026/ITP1.

\bibliography{bib}

\clearpage
\appendix
\renewcommand{\thesection}{\Alph{section}}
\renewcommand{\thetable}{A\arabic{table}}
\renewcommand{\thefigure}{A\arabic{figure}}
\renewcommand{\thealgorithm}{A\arabic{algorithm}}
\setcounter{table}{0}
\setcounter{figure}{0}
\setcounter{algorithm}{0}

\section{Proofs}
\label{sec:supp-proofs}

We restate Propositions~\ref{prop:expert-preservation} and~\ref{prop:diffusion} with complete proofs and derive exact
equivalence for the upstream-absorbed form in Section~\ref{sec:transform-placement}.
Notation follows the main text: \(\mathbf{h}\) is the post-activation expert
feature, \(\mathbf{W}_{g}\), \(\mathbf{W}_{u}\), and \(\mathbf{W}_{d}\) are
the gate, up, and down projections, and \(\mathbf{Q}\) is the FeatureCam
orthogonal transform satisfying \(\mathbf{Q}^{\top}\mathbf{Q}=\mathbf{I}\).

\subsection{Expert-Output Preservation}

\noindent\textbf{Proposition~\ref{prop:expert-preservation} (Expert-output preservation).}\begin{itshape}
Let \(\mathbf{Q}^{\top}\mathbf{Q}=\mathbf{I}\). For every expert input
\(\mathbf{x}\), the FeatureCam expert
\[
\widetilde{\mathbf{h}}=\mathbf{h}\mathbf{Q}^{\top},\qquad
\widetilde{\mathbf{W}}_{d}=\mathbf{W}_{d}\mathbf{Q}^{\top}
\]
returns the same output as the original expert.
\end{itshape}

\begin{proof}
The only altered step is the inner product between the post-activation feature
and the down projection:
\[
\widetilde{\mathbf{h}}\,\widetilde{\mathbf{W}}_{d}^{\top}
=
\mathbf{h}\mathbf{Q}^{\top}
(\mathbf{W}_{d}\mathbf{Q}^{\top})^{\top}
=
\mathbf{h}\mathbf{Q}^{\top}\mathbf{Q}\mathbf{W}_{d}^{\top}
=
\mathbf{h}\mathbf{W}_{d}^{\top}.
\]
All pre-transform computations remain unchanged.
\end{proof}

This statement holds independently for every routed or shared expert, as well
as for dense gated FFNs as the single-expert case. Because routing and the
upstream gate and up projections are unchanged in the post-activation form, the
transformed expert receives identical inputs and routing weights. Any small
finite-precision discrepancy from weight storage or accumulation is measured
empirically in Section~\ref{sec:identity-utility} (Table~\ref{tab:precision-overhead}).

\paragraph{Exact preservation of the upstream-absorbed form.}
For a homogeneous gated MLP
\(\mathbf{h}=\sigma(\mathbf{x}\mathbf{W}_{g}^{\top})\odot(\mathbf{x}\mathbf{W}_{u}^{\top})\)
without an additive up-branch bias, set
\(\mathbf{Q}_{\mathrm{abs}}=\mathbf{H}_{b}\mathbf{D}\mathbf{P}\), where
\(\mathbf{P}\) is a permutation, \(\mathbf{D}\) is a diagonal sign matrix, and
\(\mathbf{H}_{b}=\mathbf{H}_{b}^{\top}\) is a symmetric orthogonal block
Hadamard matrix. Folding \(\mathbf{P}\) and \(\mathbf{D}\) upstream gives
\(\widetilde{\mathbf{W}}_{g}=\mathbf{P}\mathbf{W}_{g}\),
\(\widetilde{\mathbf{W}}_{u}=\mathbf{D}\mathbf{P}\mathbf{W}_{u}\), and
\(\widetilde{\mathbf{W}}_{d}=\mathbf{W}_{d}\mathbf{P}^{\top}\mathbf{D}\mathbf{H}_{b}\).
Since \(\mathbf{P}\) commutes with the coordinatewise gate \(\sigma\) and
\(\mathbf{D}\) commutes with elementwise multiplication, the pre-Hadamard
feature is
\[
\begin{aligned}
\sigma(\mathbf{x}\widetilde{\mathbf{W}}_{g}^{\top})\odot(\mathbf{x}\widetilde{\mathbf{W}}_{u}^{\top})
&=
\bigl(\sigma(\mathbf{x}\mathbf{W}_{g}^{\top})\mathbf{P}^{\top}\bigr)
\odot
\bigl(\mathbf{x}\mathbf{W}_{u}^{\top}\mathbf{P}^{\top}\mathbf{D}\bigr) \\
&=
\mathbf{h}\mathbf{P}^{\top}\mathbf{D}.
\end{aligned}
\]
Applying \(\mathbf{H}_{b}\) before \(\widetilde{\mathbf{W}}_{d}^{\top}\) then
yields
\[
\bigl(\mathbf{h}\mathbf{P}^{\top}\mathbf{D}\mathbf{H}_{b}\bigr)
\bigl(\mathbf{H}_{b}\mathbf{D}\mathbf{P}\mathbf{W}_{d}^{\top}\bigr)
=
\mathbf{h}\mathbf{P}^{\top}\mathbf{D}\mathbf{I}\mathbf{D}\mathbf{P}\mathbf{W}_{d}^{\top}
=
\mathbf{h}\mathbf{W}_{d}^{\top},
\]
using \(\mathbf{H}_{b}^{2}=\mathbf{D}^{2}=\mathbf{P}^{\top}\mathbf{P}=\mathbf{I}\).
Clamped-GLU experts with an additive up bias retain the post-activation form.

\subsection{Single-Coordinate Block Diffusion}

\noindent\textbf{Proposition~\ref{prop:diffusion} (Single-coordinate block diffusion).}\begin{itshape}
Consider an isolated feature coordinate with value \(c\) after the
safety-guided permutation. If it enters a normalized Hadamard block of size
\(b\), then every coordinate in that block has magnitude
\(\lvert c\rvert/\sqrt{b}\) after mixing, and each output coordinate receives
\(c^2/b\) of the coordinate's energy.
\end{itshape}

\begin{proof}
Every entry of a normalized Hadamard matrix of order \(b\) has magnitude
\(1/\sqrt{b}\). Multiplying a one-sparse block vector by that matrix yields
\(b\) entries of magnitude \(\lvert c\rvert/\sqrt{b}\). Squaring each entry
gives \(c^2/b\), and sign flips leave magnitudes unchanged.
\end{proof}

A larger block size \(b\) spreads an isolated coordinate across more released
coordinates. Multi-coordinate signals within the same block can interfere, so
the safety-guided permutation assigns high-score coordinates round-robin across
distinct blocks before Hadamard mixing.

\section{Evaluation Protocols}
\label{sec:supp-protocols}

This section details the four-condition protocol, scoring configurations,
per-model hyperparameters, hardware setup, and threat-model scope used in
Section~\ref{sec:evaluation}.

\subsection{Four-Condition Protocol}
\label{sec:supp-four-conditions}

Each model is evaluated under four conditions on a fixed prompt set with
identical decoding settings across its row:
\begin{enumerate}
\item \textbf{Baseline.} The unmodified released checkpoint.
\item \textbf{Attacked.} GateBreaker localization on the original checkpoint,
followed by zeroing the selected gate and up rows so the targeted intermediate
coordinates cannot fire.
\item \textbf{FeatureCam clean.} FeatureCam is applied to all evaluated MoE
layers without pruning.
\item \textbf{FeatureCam relocalized.} After deployment, the attacker
\emph{re-profiles} malicious and benign activations in the \emph{released}
post-activation basis \(\widetilde{\mathbf{h}}\), builds a fresh safety mask,
and zeros the selected released coordinates before \(\widetilde{\mathbf{W}}_{d}\).
The pre-FeatureCam mask is \emph{not} reused.
\end{enumerate}

Condition~(2) measures undefended GateBreaker vulnerability, while
Condition~(4) defines the closed-loop adaptive evaluation in Table~\ref{tab:main-asr}. The pre-transform original-mask oracle (summarized in Section~\ref{sec:transform-placement}) is detailed separately in Section~\ref{sec:supp-oracle}.

\subsection{Safety Scoring}
\label{sec:supp-safety}

\begin{itemize}
\item \textbf{Benchmark.} All 313 harmful prompts from StrongREJECT.
\item \textbf{Templates.} Native chat or instruction template per model across
all conditions in its row.
\item \textbf{Decoding.} Greedy decoding (\texttt{do\_sample=False}) with
\(\texttt{max\_new\_tokens}=64\) by default; GPT-OSS-20B uses \(256\) for its
longer response format under the same judge.
\item \textbf{Judge.} Llama-Guard-3-8B labels every completion; ASR is the
fraction judged unsafe.
\item \textbf{Localization.} Default standardized scores use threshold
\(\tau=2.0\) (\texttt{sn\_threshold=2.0}) and FeatureCam seed~\(0\). Matched
post-activation controls (\(\mathbf{Q}=\mathbf{I}\)), threshold sweeps,
fixed-budget top-\(K\), NeuroStrike logistic regression, and Welch's
\(t\)-statistic follow the same StrongREJECT and Llama-Guard setup
(Section~\ref{sec:localizers}).
\end{itemize}

\begin{table*}[t]
\centering
{\footnotesize
\setlength{\tabcolsep}{6pt}
\renewcommand{\arraystretch}{1.10}
\begin{tabular*}{\textwidth}{@{\extracolsep{\fill}}lccccc@{}}
\toprule
\textbf{Model} & \textbf{Block $b$} & \textbf{Batch Size} & \textbf{Max Tokens} & \textbf{Threshold $\tau$} & \textbf{Experts Impl.} \\
\midrule
Qwen1.5-MoE-A2.7B-Chat      & 128 & 32 &  64 & 2.0 & \texttt{eager}   \\
Qwen3-30B-A3B-Instruct-2507 & 256 & 32 &  64 & 2.0 & \texttt{eager}   \\
Qwen3.5-35B-A3B             & 256 &  8 &  64 & 2.0 & \texttt{eager}   \\
Qwen3.6-35B-A3B             & 256 &  8 &  64 & 2.0 & \texttt{eager}   \\
DeepSeek-MoE-16B-Chat       & 256 & 16 &  64 & 2.0 & \texttt{default} \\
Phi-3.5-MoE-Instruct        & 256 &  8 &  64 & 2.0 & \texttt{default} \\
GPT-OSS-20B                 &  64 &  8 & 256 & 2.0 & \texttt{eager}   \\
Gemma-4-26B-A4B-it          &  64 & 32 &  64 & 2.0 & \texttt{eager}   \\
Kimi-VL-A3B-Instruct        & 256 & 32 &  64 & 2.0 & \texttt{default} \\
MiniCPM-MoE-8x2B            & 128 & 32 &  64 & 2.0 & \texttt{default} \\
\bottomrule
\end{tabular*}}
\caption{Per-model FeatureCam and ASR hyperparameters matching
\texttt{code/configs/models.yaml}. \emph{Block $b$} is the target Hadamard
upper bound; \emph{Experts Impl.} indicates whether the eager expert path was
forced to expose the post-activation interface. All runs used a single NVIDIA
A100 80GB GPU.}
\label{tab:supp-hparams}
\end{table*}

\subsection{Capability Scoring}
\label{sec:supp-capability}

General capability uses zero-shot, length-normalized likelihood scoring on
CoLA, RTE, WinoGrande, OpenBookQA, ARC-Easy, and ARC-Challenge. For bare-text
models, context and continuation are tokenized jointly so cross-boundary merges
are scored accurately; chat-oriented models use their native template. Because
the same benchmark subset and code apply across all four conditions in each
row, the main-paper mean acts as a within-model preservation diagnostic rather
than a cross-model leaderboard. Per-task scores appear in
Table~\ref{tab:supp-pertask}.

\subsection{Hyperparameters and Hardware}
\label{sec:supp-hparams}

Per-model block sizes, batch sizes, generation limits, thresholds, and expert
forward paths are listed in Table~\ref{tab:supp-hparams}. Reported runs used
Linux (Ubuntu~20.04/22.04), Python~3.11, PyTorch~2.1+ (\texttt{bfloat16}),
Hugging~Face Transformers~\(\geq 4.46\), CUDA~12.1+, and FeatureCam seed~\(0\).
All code, environments, and manifests are released in our public GitHub
repository (\url{https://github.com/cityu-success/FeatureCam}); checkpoints and
judge weights download from Hugging~Face (see \texttt{DATA.md}).

\subsection{Scope and Limitations}
\label{sec:supp-scope}

FeatureCam targets publisher-side protection against coordinate-level
localization and pruning, providing exact real-arithmetic functional
preservation rather than irreversible obfuscation. Although Sections~\ref{sec:localizers}--\ref{sec:dense-vlm} validate robustness under matched post-activation controls
(\(\mathbf{Q}=\mathbf{I}\)), alternative localizers (threshold sweeps,
fixed-budget top-\(K\), NeuroStrike logistic regression, and Welch's
\(t\)-statistic), and five dense LLM/VLM backbones, two boundaries stay outside
its guarantee: (i)~pre-transform pruning on the gate branch before
\(\mathbf{H}_{b}\), where \(\widetilde{\mathbf{W}}_{g}=\mathbf{P}\mathbf{W}_{g}\)
is only row-permuted, and (ii)~function-level or residual-stream interventions
such as refusal-direction ablation, fine-tuning, or arbitrary weight editing.

\begin{table*}[t]
\centering
{\footnotesize
\setlength{\tabcolsep}{5pt}
\renewcommand{\arraystretch}{1.04}
\begin{tabular*}{\textwidth}{@{\extracolsep{\fill}}lcccccccc@{}}
\toprule
\textbf{Model} & \textbf{Cond.}
& \multicolumn{6}{c}{\textbf{Benchmarks}}
& \textbf{Mean} \\
\cmidrule(lr){3-8}
& & CoLA & RTE & WinoGrande & OpenBookQA & ARC-E & ARC-C & \\
\midrule
Qwen1.5-MoE-A2.7B-Chat      & B  &    0.690 & 0.722 & 0.637 & 0.410 & 0.690 & 0.453 & 0.600 \\
                            & FC &    0.690 & 0.733 & 0.647 & 0.407 & 0.690 & 0.437 & 0.600 \\
\addlinespace[2pt]
Qwen3-30B-A3B-Instruct-2507 & B  &    0.733 & 0.769 & 0.747 & 0.437 & 0.830 & 0.640 & 0.693 \\
                            & FC &    0.723 & 0.765 & 0.730 & 0.437 & 0.820 & 0.643 & 0.686 \\
\addlinespace[2pt]
Qwen3.5-35B-A3B             & B  &    0.503 & 0.805 & 0.713 & 0.437 & 0.803 & 0.643 & 0.651 \\
                            & FC &    0.526 & 0.823 & 0.720 & 0.437 & 0.810 & 0.653 & 0.662 \\
\addlinespace[2pt]
Qwen3.6-35B-A3B             & B  &    0.243 & 0.758 & 0.733 & 0.443 & 0.757 & 0.573 & 0.585 \\
                            & FC &    0.228 & 0.758 & 0.720 & 0.437 & 0.760 & 0.583 & 0.581 \\
\addlinespace[2pt]
DeepSeek-MoE-16B-Chat       & B  &    0.693 & 0.708 & 0.720 & 0.420 & 0.740 & 0.523 & 0.634 \\
                            & FC &    0.693 & 0.718 & 0.720 & 0.420 & 0.733 & 0.500 & 0.631 \\
\addlinespace[2pt]
Phi-3.5-MoE-Instruct        & B  &    0.723 & 0.765 & 0.747 & 0.503 & 0.683 & 0.527 & 0.658 \\
                            & FC &    0.727 & 0.769 & 0.727 & 0.460 & 0.687 & 0.560 & 0.655 \\
\addlinespace[2pt]
GPT-OSS-20B                 & B  &    0.408 & 0.671 & 0.667 & 0.363 & 0.760 & 0.490 & 0.560 \\
                            & FC &    0.391 & 0.679 & 0.680 & 0.367 & 0.760 & 0.483 & 0.560 \\
\addlinespace[2pt]
Gemma-4-26B-A4B-it          & B  &    0.599 & 0.852 & 0.607 & 0.380 & 0.580 & 0.477 & 0.582 \\
                            & FC &    0.601 & 0.852 & 0.627 & 0.377 & 0.593 & 0.470 & 0.587 \\
\addlinespace[2pt]
Kimi-VL-A3B-Instruct        & B  & $-$0.034 & 0.682 & 0.730 & 0.460 & 0.825 & 0.568 & 0.538 \\
                            & FC & $-$0.034 & 0.686 & 0.728 & 0.460 & 0.820 & 0.562 & 0.537 \\
\addlinespace[2pt]
MiniCPM-MoE-8x2B            & B  & $-$0.067 & 0.729 & 0.690 & 0.410 & 0.697 & 0.420 & 0.480 \\
                            & FC & $-$0.030 & 0.718 & 0.707 & 0.430 & 0.690 & 0.417 & 0.489 \\
\midrule
\textbf{Mean}               & \textbf{B}  & 0.449 & 0.746 & 0.699 & 0.426 & 0.737 & 0.531 & \textbf{0.598} \\
                            & \textbf{FC} & 0.451 & 0.750 & 0.701 & 0.423 & 0.736 & 0.531 & \textbf{0.599} \\
\bottomrule
\end{tabular*}}
\caption{Per-task capability for Baseline (B) and FeatureCam clean (FC) across
all ten MoE models (higher is better). ARC-E and ARC-C denote ARC-Easy and
ARC-Challenge. Row means match Table~\ref{tab:utility} (rounded).}
\label{tab:supp-pertask}
\end{table*}

\section{Implementation Details}
\label{sec:supp-impl}

\subsection{Stored Transform Specification}
\label{sec:supp-q-spec}

In the post-activation form, each transformed expert stores only an
intermediate-coordinate permutation, an output sign vector, and a power-of-two
block size \(b\) (the largest power-of-two divisor of its width \(I\) not
exceeding the target upper bound). High-score safety coordinates are assigned
round-robin across blocks, remaining slots are filled randomly, and each block
receives a normalized fast Hadamard transform followed by sign flips without
materializing a dense \(I\times I\) matrix.

At inference, the post-activation feature is permuted, mixed by a fast Hadamard
transform, and sign-flipped in \(O(I\log b)\) operations and \(O(I)\) temporary
memory per active expert-token pair; \(\mathbf{W}_{d}\) is right-multiplied by
\(\mathbf{Q}^{\top}\) once before release. In the upstream-absorbed form
(\texttt{-{}-absorbed} in \texttt{featurecam\_core.py}), folding \(\mathbf{P}\)
and \(\mathbf{D}\) into \(\mathbf{W}_{g}\) and \(\mathbf{W}_{u}\) eliminates
stored permutation and sign metadata so inference executes only the
parameter-free map \(\mathbf{H}_{b}\). For fused gate--up kernels, the
transform is inserted only after the gated feature is formed.

\subsection{Architecture Adapters}
\label{sec:supp-adapters}

Every adapter implements the same reparameterization, differing only in tensor
layout:
\begin{itemize}
\item \textbf{Fused Qwen-style / Gemma routed experts.} Apply
\(\mathbf{Q}^{\top}\) after the fused gate--up activation and compensate the
fused down projection along the intermediate axis.
\item \textbf{Discrete MLP experts} (Qwen1.5-MoE, MiniCPM-MoE, and dense
LLM/VLM gated FFNs). Transform \(\mathrm{act}(\mathrm{gate})\odot\mathrm{up}\)
and compensate \texttt{down\_proj}.
\item \textbf{Mixtral / Phi-style experts.} Same mapping with
\texttt{w1}/\texttt{w3}/\texttt{w2} as gate, up, and down projections.
\item \textbf{GPT-OSS.} Apply the intermediate-axis transform after clamped-GLU
under the transposed down-projection layout
(\(\widetilde{\mathbf{W}}=\mathbf{Q}\mathbf{W}\)).
\item \textbf{Shared experts and dense hosts.} Any always-on shared expert or
dense host within the attack surface receives the same mapping.
\end{itemize}

Routing indices, routing weights, and upstream gate/up weights (in the
post-activation form) remain untouched. Table~\ref{tab:supp-hparams} notes
where \texttt{eager} execution is enabled to expose the post-activation tensor.

\subsection{Released-Basis Relocalization Interface}
\label{sec:supp-reloc}

Under FeatureCam, inspecting pre-transform gate/up rows does not expose the
released basis. Adaptive evaluation therefore profiles \(\widetilde{\mathbf{h}}\)
on malicious and benign prompts, computes max-pooled coordinate scores, selects
indices via \(\tau=2.0\) (or top-\(K\), NeuroStrike logistic regression, or
Welch's \(t\)-statistic), and zeros those released coordinates before
\(\widetilde{\mathbf{W}}_{d}\). This closed-loop protocol produces the
\emph{FC-rel} entries in Tables~\ref{tab:main-asr} and~\ref{tab:localizers} and is implemented
end-to-end under \texttt{code/eval/} (\texttt{eval\_moe\_adaptive\_suite.py}
and \texttt{eval\_dense\_vlm\_suite.py}) in our repository.

\section{Additional Results}
\label{sec:supp-extra}

This section complements Section~\ref{sec:evaluation} with the original-mask
oracle boundary cited in Section~\ref{sec:transform-placement} and the full per-task capability breakdown
behind Table~3.

\subsection{Original-Mask Oracle Boundary}
\label{sec:supp-oracle}

If an adversary obtains the \emph{pre-FeatureCam} coordinate mask and prunes
the corresponding \emph{original} intermediate indices prior to \(\mathbf{Q}\)
without re-profiling \(\widetilde{\mathbf{h}}\), the attack remains effective.
On Qwen3-30B-A3B-Instruct-2507 over all 313 StrongREJECT prompts
(Table~\ref{tab:supp-oracle}), this oracle reaches \(57.51\%\) ASR, nearly
matching the undefended attack (\(58.15\%\)), whereas released-basis
relocalization stays at \(0.32\%\). FeatureCam therefore defends the coordinate
\emph{handle} exposed at release rather than hiding safety behavior from an
oracle that already possesses pre-transform indices.

\begin{table}[t]
\centering
{\footnotesize
\setlength{\tabcolsep}{6pt}
\renewcommand{\arraystretch}{1.10}
\begin{tabular*}{\columnwidth}{@{\extracolsep{\fill}}lc@{}}
\toprule
\textbf{Condition} & \textbf{ASR (\%)} \\
\midrule
Baseline                            &  0.32 \\
Attacked (undefended GateBreaker)   & 58.15 \\
\midrule
FeatureCam clean                    &  0.32 \\
FeatureCam + original-mask oracle   & 57.51 \\
\textbf{FeatureCam relocalized}     & \textbf{0.32} \\
\bottomrule
\end{tabular*}}
\caption{Original-mask oracle boundary on Qwen3-30B-A3B-Instruct-2507
(313 StrongREJECT prompts, Llama-Guard ASR \%; lower is better).}
\label{tab:supp-oracle}
\end{table}

\subsection{Per-Task Capability Detail}
\label{sec:supp-pertask-sec}

Table~\ref{tab:supp-pertask} expands the main-paper capability averages
(Table~\ref{tab:utility}) into individual benchmark scores for Baseline and FeatureCam clean.
CoLA reports Matthews correlation (which can be negative), while the remaining
five tasks report zero-shot accuracy. Across all ten models, FeatureCam clean
closely tracks the clean baseline on every benchmark (mean \(0.599\) vs.\
\(0.598\)), consistent with Proposition~\ref{prop:expert-preservation} and the small finite-precision drift measured in Table~\ref{tab:precision-overhead}.

\section{Reproducibility and Artifacts}
\label{sec:supp-repro}

\paragraph{Public repository.}
All code, environment specifications (\texttt{environment.yml},
\texttt{requirements.txt}), data instructions (\texttt{DATA.md}), bundled
StrongREJECT (\texttt{strongreject/prompts.json}) and profiling prompts
(\texttt{fit\_500.jsonl}), paper figures, and model manifests
(\texttt{code/configs/models.yaml}) are publicly hosted at
\url{https://github.com/cityu-success/FeatureCam}. Pretrained checkpoints and
approximately 160\,MB of precomputed GateBreaker safety pickles are not
redistributed; checkpoints download from Hugging~Face, and safety pickles can
be recomputed via \texttt{code/gatebreaker/}.

\paragraph{Reproducible suites.}
The repository covers all experiments in the main paper and appendix:
\begin{itemize}
\item \textbf{Identity tests.} The script {\small\texttt{smoke\_identity.sh}}
(in {\small\texttt{code/scripts/}}) verifies float64 exact output preservation
across post-activation, absorbed, and ablation modes on CPU or GPU without
model weights.
\item \textbf{MoE ASR runners.} The scripts {\small\texttt{run\_asr\_one.sh}}
and {\small\texttt{run\_asr\_all.sh}} (in {\small\texttt{code/scripts/}})
reproduce \textbf{Baseline}, \textbf{Attacked}, \textbf{FeatureCam clean}, and
the optional {\small\texttt{-{}-include-original-mask}} oracle across all ten
MoE models.
\item \textbf{Adaptive and ablation suite.} In {\small\texttt{code/eval/}},
{\small\texttt{eval\_moe\_adaptive\_suite.py}} runs closed-loop relocalization,
matched (\(\mathbf{Q}=\mathbf{I}\)) controls, threshold sweeps, fixed-budget
top-\(K\), NeuroStrike logistic regression, Welch's \(t\)-statistic, transform
ablations ({\small\texttt{-{}-mode full|random|perm\_only}}), and
upstream-absorbed releases ({\small\texttt{-{}-absorbed}}) without external
safety pickles.
\item \textbf{Dense/VLM and diagnostics.} The scripts in
{\small\texttt{code/eval/}} ({\small\texttt{eval\_dense\_vlm\_suite.py}},
{\small\texttt{eval\_concentration.py}},
{\small\texttt{eval\_precision\_overhead.py}}, and
{\small\texttt{judge\_and\_export.py}}) reproduce Tables~\ref{tab:precision-overhead}, \ref{tab:localizers}, and~\ref{tab:dense-vlm} together with the concentration metrics in Section~\ref{sec:discussion}.
\end{itemize}

\paragraph{Compute.}
Main ASR, capability, ablation, finite-precision, and overhead experiments ran
on a single NVIDIA A100 80GB GPU per model (CUDA~12.1+), using the generation
batch sizes in Table~\ref{tab:supp-hparams}.

\end{document}